\documentclass[journal]{IEEEtran}

\usepackage{hhline}
\usepackage{color, colortbl}
\usepackage{multirow}
\usepackage[T1]{fontenc}
\usepackage{times}
\usepackage{epsfig}
\usepackage{graphicx}
\usepackage{amsmath}
\usepackage{amssymb}
\usepackage{subcaption}
\usepackage[utf8]{inputenc}
\usepackage{lipsum}
\usepackage{booktabs}
\usepackage{xcolor}
\usepackage{makecell}
\usepackage{url}
\usepackage{authblk}

\usepackage{xurl}
\usepackage[bookmarks=false,hidelinks]{hyperref}
\hypersetup{pdftitle={Anatomy of Wrongful Arrests: Automated Face Recognition, Evidentiary Independence, and Probable Cause},pdfauthor={Michael C. King and Kevin W. Bowyer},pdfsubject={Wrongful arrests in AFR-assisted criminal investigations},pdfkeywords={automated face recognition, wrongful arrest, evidentiary independence, probable cause}}

\definecolor{lightgray}{gray}{0.9}
\definecolor{lightblue}{rgb}{0.93,0.95,1.0}

\usepackage{cite}

\usepackage{etoolbox}
\makeatletter
\expandafter\patchcmd\csname\string\IEEEbiography\endcsname
  {\vskip \@IEEEBIOskipN plus 1fil minus 0\baselineskip}
  {\vskip 2\baselineskip}
  {\typeout{Biography spacing adjusted}}
  {\typeout{WARNING: Biography spacing adjustment failed}}
\makeatother

\begin{document}

\title{Anatomy of Wrongful Arrests: Automated Face Recognition, Evidentiary Independence, and Probable Cause}

\author[1]{Michael C. King,~\IEEEmembership{Senior Member,~IEEE}}
\author[2]{Kevin W. Bowyer,~\IEEEmembership{Fellow,~IEEE}}
\affil[1]{Florida Tech Research Institute, Melbourne, Florida}
\affil[2]{University of Notre Dame, Notre Dame, Indiana}

\markboth{PREPRINT}{PREPRINT}

\maketitle

\begin{abstract}
Automated face recognition (AFR) technology has been shown to be highly accurate at identifying candidates in large galleries under favorable conditions, yet publicly documented investigations have led to the arrest of innocent individuals after AFR was used. These outcomes cannot be explained by matching accuracy alone. This qualitative study examines law-enforcement-initiated AFR investigations and traces how an algorithmically generated candidate, subsequently advanced as an investigative lead, can acquire unwarranted evidentiary significance. The analysis also considers cases in which a person is correctly identified in imagery but is incorrectly associated with the alleged criminal offense. Probe quality, gallery composition, candidate selection, the qualifications and actions of human reviewers, and subsequent investigative decisions all affect that progression. We distinguish visual assessments that depend upon an AFR-originated suspect hypothesis from evidence whose probative value independently connects the person to the alleged criminal event. A post-AFR photo lineup selection or an investigator's agreement may provide useful information without necessarily establishing such independence. Accordingly, a framework is proposed that calls for independently probative evidence before arrest when AFR originated the suspect hypothesis; it is a proposed operational safeguard, not a categorical statement of existing Fourth Amendment law. We also address suspect provenance, disclosure in arrest-warrant applications, differences among professional recommendations, demographic performance, and the benefits of responsible AFR use. The aim is to preserve valuable investigative capabilities while reducing the likelihood that an identity hypothesis will form the basis of a wrongful arrest.
\end{abstract}


\IEEEpeerreviewmaketitle

\section{Introduction}
\label{sec:introduction}

Automated face recognition (AFR) presents an apparent paradox for contemporary law enforcement. Face recognition has been used operationally by U.S. law enforcement since at least the early 2000s \cite{pinellas2010}, and modern algorithms can achieve high accuracy under favorable evaluation conditions, including large-scale identification searches \cite{nist2018advance,nist_frte_1n_2026}. Yet publicly documented cases demonstrate that innocent individuals have been arrested after AFR contributed to their identification as suspects. The apparent tension becomes understandable when algorithmic accuracy measured under specified evaluation conditions is distinguished from the performance of AFR systems as configured and used in criminal investigations, as well as from the broader investigative and legal processes through which their results are interpreted and acted upon.

The wrongful-arrest cases examined here show how errors may arise from candidate generation and from subsequent investigative decisions. In a one-to-many search, a crime-scene probe image is compared against a gallery to generate candidates for human review, not to establish identity or probable cause. Probe image quality, gallery composition, candidate-list configuration, and human review influence which candidates are subsequently advanced as investigative leads. Once a candidate has been advanced as an investigative lead, subsequent visual assessments may appear to corroborate the identification, even when they rely on the same underlying facial information or are influenced by the initial selection of that candidate. The resulting concern is not simply whether the algorithm produces an incorrect candidate, but whether the subsequent investigation adequately evaluates the suspect hypothesis and establishes an evidentiary basis connecting the individual to the alleged offense.

\begin{figure*}[t]
    \centering
    \includegraphics[width=\textwidth]{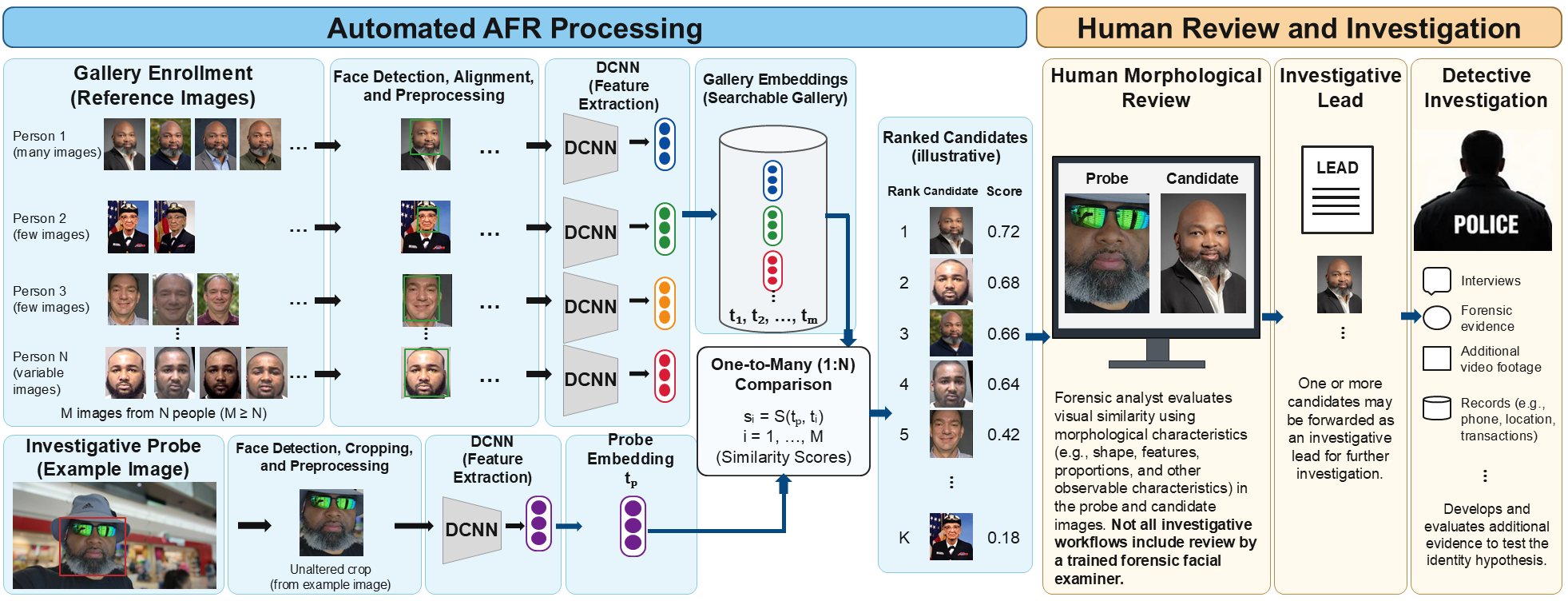}
    \caption{Investigative AFR workflow. Reference images are processed into representations that form the searchable gallery. An investigative probe is processed into a compatible representation and compared against the gallery in a one-to-many search. The illustration shows candidate screening and human review before a candidate is forwarded as an investigative lead; procedures vary across agencies, and some investigations do not document a formal examiner stage. Neither candidate-list inclusion nor human selection, by itself, establishes identity or probable cause.
    }
    \label{fig:afr_workflow}
\end{figure*}

Figure~\ref{fig:afr_workflow} shows the technical and human processes that convert crime-scene imagery into an investigative lead. An investigative probe is searched against a gallery of images, and any returned candidates may undergo screening or a structured morphological examination (a systematic comparison of observable facial characteristics by a trained examiner) before an investigative lead is sent to the detective.
The figure illustrates a formal examination pathway; it does not imply that every agency employs a trained examiner for every search. In the illustrated workflow, a deep convolutional neural network (DCNN) generates numerical face representations for comparison. The workflow ends at the investigative lead rather than at a determination of identity or probable cause. Whether the person identified through that investigative lead can be lawfully arrested depends on the evidence developed during the subsequent investigation and presented in an arrest affidavit or warrant application.

The problem is therefore sociotechnical: decisions by software operators, examiners, detectives, supervisors, and courts all affect what happens after a search. An incorrect candidate rejected during review may have little consequence; one that survives can shape later identification procedures and ultimately the evidence presented to support arrest. The relevant question is therefore not simply whether an AFR system can make an error, but how an uncertain investigative lead can acquire sufficient apparent evidentiary weight to contribute to the arrest of an innocent person.

This paper examines documented law-enforcement AFR investigations leading to wrongful arrests and, in one separately identified case, a felony prosecution initiated by summons. The primary focus is AFR-originated suspect nomination, with an additional case illustrating correct facial identification of a person in imagery mistakenly attributed to a crime. Rather than assuming a common algorithmic failure, we trace how the investigative lead entered subsequent visual identification procedures, how corroborating information was evaluated, and how the resulting evidence supported claims of probable cause. Building on established concerns regarding the reliability of AFR-derived investigative leads and subsequent identifications, this paper develops an evidentiary-independence framework for evaluating information used to establish probable cause. The framework distinguishes subsequent visual assessments from independently probative evidence, examines the roles of suspect provenance and disclosure, and introduces an operational safeguard for determining whether the original suspect hypothesis has been meaningfully tested. The analysis is intended for technology developers, investigators, legal practitioners, and policymakers whose decisions determine how AFR results are used.

\section{Background on Wrongful Arrest Cases}
\label{background}

Table~\ref{table:Wrongful_arrests} collects sixteen publicly reported custodial arrests and one separately marked felony prosecution by summons in which a law-enforcement agency initiated, requested, or commissioned an investigative AFR search. In the cases included here, the search nominated a person for suspicion or correctly identified a person in imagery investigators incorrectly treated as evidence of criminal conduct. Later proceedings or investigative findings undermined that accusation, or the prosecution was abandoned after the identification or its connection to the offense was challenged. The Johnston prosecution by summons is included as a separate case illustrating the consequences of an AFR-generated investigative lead without a custodial arrest. This is a qualitative corpus defined by investigative use and available documentation, not a count of all AFR-associated arrests nationwide.

In this article, a \emph{photographic lineup} (also called a \emph{photo lineup} or \emph{photo array}) is an identification procedure in which a suspected person's photograph is presented with filler photographs to a viewer. We use \emph{photo lineup} throughout the remainder of the manuscript.

\begin{table*}[t]
\centering
\caption{Publicly reported law-enforcement AFR-associated cases meeting the study criteria, ordered by first public reporting of AFR involvement. Sixteen involved custodial arrests; the Johnston case involved a felony summons rather than an arrest.}
\label{table:Wrongful_arrests}
\fontsize{8.4}{9.8}\selectfont
\setlength{\tabcolsep}{2.6pt}
\renewcommand{\arraystretch}{1.10}
\begin{tabular}{>{\centering\arraybackslash}p{0.43cm} >{\raggedright\arraybackslash}p{1.75cm} >{\raggedright\arraybackslash}p{2.45cm} >{\centering\arraybackslash}p{1.35cm} >{\centering\arraybackslash}p{1.45cm} >{\centering\arraybackslash}p{0.92cm} >{\centering\arraybackslash}p{1.23cm} >{\raggedright\arraybackslash}p{6.45cm}}
\toprule
\textbf{No.} & \textbf{Name} & \textbf{Jurisdiction} & \textbf{Arrest / process} & \textbf{First report} & \textbf{Delay (d)} & \textbf{Detention} & \textbf{Post-AFR identity / event assessment} \\
\midrule
1 & R. Williams & Detroit, MI & 1/9/20 & 6/24/20 & 167 & $\sim$30 h & Photo lineup; non-eyewitness \cite{hill2020williams} \\
\midrule
2 & M. Oliver & Detroit, MI & 7/31/19 & 7/10/20 & 345 & $>$2 d & Photo lineup; eyewitness \cite{anderson2020oliver,oliverComplaint2021} \\
\midrule
3 & N. Parks & Woodbridge, NJ & 2/5/19 & 12/29/20 & 693 & 10--11 d$^{a}$ & Detective visual comparison; responding officer subsequently shown a single candidate photograph \cite{aclu_parks_amicus_2024} \\
\midrule
4 & R. Reid & Jefferson Parish, LA & 11/25/22 & 1/2/23$^{b}$ & 38 & 6 d & No independent witness ID reported \cite{nola2023reid,brodkin2023reid} \\
\midrule
5 & A. Sawyer & Maryland Transit Police & 3/31/22 & 2/28/23 & 334 & 9 d & Familiar-person/LE confirmation \cite{johnson2023sawyer} \\
\midrule
6 & P. Woodruff & Detroit, MI & 2/16/23 & 8/6/23 & 171 & $\sim$11 h & Photo lineup; victim \cite{hill2023woodruff,woodruffComplaint2023} \\
\midrule
7 & C. Gatlin & St. Louis County, MO & 8/14/21 & 1/13/25 & 1248 & $\sim$17 mo & Photo lineup; victim \cite{macmillan2025arrested,gatlin2026update} \\
\midrule
8 & J. Vernau & Miami, FL & 7/2024$^{c}$ & 1/13/25 & -- & $\sim$3 d & Correctly identified in bank video, but video depicted an unrelated legitimate transaction \cite{macmillan2025arrested} \\
\midrule
9 & R. Dillon & Jacksonville Beach, FL & 8/26/24 & 2/10/25 & 168 & 1 night & Photo lineup; witness \cite{dean2025dillon,aclu2026dillon} \\
\midrule
10 & T. Williams & New York, NY & 4/21/25 & 8/26/25 & 127 & $>$2 d & Photo lineup; victim \cite{hillCramer2025trevis,cbs2025trevis} \\
\midrule
11 & J. Lorenzano-Nunez & Phoenix, AZ & 10/23/24$^{d}$ & 1/28/26 & 462 & $\sim$10 mo$^{d}$ & One of 250 candidates advanced; later forensic evidence excluded him \cite{biscobing2026aboutface} \\
\midrule
12 & B. Burgess & Orlando, FL & 8/21/25 & 2/18/26 & 181 & brief$^{e}$ & Photo lineup; witness \cite{schecker2026burgess} \\
\midrule
13 & A. Lipps & Fargo, ND & 7/14/25 & 3/15/26 & 244 & $>$5 mo & LE visual comparison \cite{ratanpal2026lipps,janos2026lipps} \\
\midrule
14 & J. Richardson & Jacksonville, FL warrant; arrested Charlotte, NC & spring 2026$^{f}$ & 6/1/26 & -- & 83--86 d$^{f}$ & Two separate photo lineups; victim and victim's brother \cite{brand2026richardson,gavino2026richardson} \\
\midrule
15 & B. Johnston$^{*}$ & Salt Lake City, UT & Summons$^{g}$ & 6/18/26 & -- & Not jailed & AFR-led felony summons; prosecution dismissed following rebuttal evidence \cite{spiewak2026johnston} \\
\midrule
16 & Nick (surname withheld) & Jacksonville, FL & 5/22/25 & 9/28/26 & 494 & 1 night & Reported AFR identification of man shown in photographs; another individual controlled the account and sent the messages$^{h}$ \cite{payne2026nick,websterbass2026nick} \\
\midrule
17 & A. Vizcay Osorio & Florence, KY; arrested in FL & 1/9/25 & 11/10/26 & 670 & 15 d & Detective visual comparison alleged; no formal examiner review established$^{i}$ \cite{osorio_kilmer_2026,scarcella2026osorio} \\
\midrule
\multicolumn{8}{p{17.55cm}}{\footnotesize
$^{a}$Published accounts differ between ten and eleven days. 
$^{b}$The earliest located AFR-specific Reid report is January 2, 2023; some indexing gives December 31, 2022. 
$^{c}$The exact July 2024 arrest date for Vernau was not verified, so the reporting delay is not calculated.
$^{d}$Lorenzano-Nunez was first arrested in Mexico on an undetermined date; the October 23, 2024 date is his verified Phoenix booking after extradition, used for the reported interval.
$^{e}$Burgess's custodial duration was not established precisely.
$^{f}$Richardson's exact arrest day remains unverified and accounts differ on timing. He reported 33 days in North Carolina and approximately 50 days in Florida; other reporting describes 53 days in Florida, implying a total of about 83--86 days. No precise reporting delay is calculated \cite{gavino2026richardson,reason2026richardson}.
$^{g}$The specific summons issuance date is not confirmed; no custodial arrest was reported.
$^{h}$Face-recognition use was reported from Nick's account of what investigators told him; underlying search records and the specific matching result have not been independently reviewed. The reporting withholds his surname.
$^{i}$Osorio's arrest and release dates are described in the November 9, 2026 court opinion. Exclusive reliance on AFR is an allegation accepted as true for the court's pleading-stage analysis; a trained forensic examination has not been established from the available public opinion.
$^{*}$Johnston is a prosecution by summons, not a wrongful-arrest event.} \\
\bottomrule
\end{tabular}
\end{table*}

These case-selection criteria exclude private-party facial searches that were not performed at law enforcement's request, even when police subsequently received a privately generated name. The exclusions include Kimberlee Williams and Harvey Murphy, whose leads reportedly came from privately conducted searches \cite{aclu2026kimberlee,murphy_2024_court}. The privately operated casino identification in Jason Killinger's case presents a different initial purpose \cite{aclu_nv_killinger_2026}. Kylese Perryman is also excluded because the court record describes an AFR search that returned no match, followed by a separate manual visual selection \cite{perryman_2025_order}. These exclusions do not imply that the alleged harms are less serious; they preserve a common analytic boundary around investigative searches initiated or commissioned under government authority. Jason Vernau, by contrast, remains within the law-enforcement sample but illustrates a different failure: AFR reportedly correctly identified him in bank footage that recorded a legitimate transaction, yet that footage was mistakenly associated with a fraudulent transaction \cite{macmillan2025arrested}.

The Jacksonville case involving a man identified publicly as ``Nick'' illustrates a related but distinct attribution failure. During a 2025 undercover investigation, Richard Steven Cook reportedly used photographs of Nick in messages sent through a social-media account. Nick was arrested after police identified the person in the photographs, but subsequent account investigation and Cook's admission linked the messages to Cook rather than Nick. In investigative reporting, Nick recalled being told by officers that facial recognition had been used to identify him; the underlying AFR query and output have not been independently examined in the available public sources. The case is included on that qualified reporting basis, not characterized as an established algorithmic non-mate error. Its significance is the distinction between the person depicted in an image and the person responsible for the alleged criminal communications \cite{payne2026nick,websterbass2026nick}.

The table orders cases by the earliest located public disclosure of AFR involvement, not by arrest date. The reporting delay represents the elapsed time between the arrest and that disclosure, where both dates could be established. These intervals may be substantial and should not be interpreted as evidence that AFR involvement was unknown before the reported date. Where sources disagree, disputed dates and unverified intervals are qualified rather than silently resolved.

\subsection{Case Selection and Analytical Approach}
\label{sec:case_method}
The analysis draws on published accounts, police or charging materials, court records, litigation allegations, and agency guidance as cited. For each case we ask how AFR entered the investigation, what human or other identification followed, what evidence actually connected the identified person to the alleged offense, and what contrary information emerged. Allegations in pleadings are not treated as adjudicated facts, nor is an unreported review step assumed to have occurred or not occurred. The public record is shaped by litigation, disclosure, and reporting and cannot establish the prevalence of error or the comparative accuracy of particular AFR algorithms.

Several cases proceeded from an AFR candidate to a photo lineup, including Robert Williams, Michael Oliver, Porcha Woodruff, Christopher Gatlin, Robert Dillon, Trevis Williams, Beau Burgess, and Jalil Richardson; others involved investigator or familiar-person visual assessment. These are distinct forms of human involvement, not interchangeable forensic examinations. The available records do not support a reliable count of cases involving formally trained morphological examiners: a reported visual review or confirmation may not identify the reviewer's qualifications, the training received, or the method performed. The table therefore describes documented post-AFR actions rather than assuming they were formal forensic examinations \cite{fiswg_methodology_2026}. A subsequent human judgment can be relevant without necessarily adding information independent of the facial-identification hypothesis that selected the person for scrutiny. In other cases, physical or documentary records could have tested the hypothesis: fingerprint or DNA evidence, location information, work records, or an account of the transaction depicted. We examine that evidentiary distinction after describing candidate generation and review.

\section{From Probe Image to Investigative Lead}
\label{sec:probe_to_lead}

An investigative AFR search may turn a crime-scene image into a name for further investigation, but the search result alone does not identify the perpetrator. An investigative search is intended to nominate candidates rather than autonomously establish the identity of the person depicted in the probe, and its output must be interpreted in light of the procedures used to generate and review those candidates \cite{fiswg_investigative_leads_2026,MSP_SNAP}. Figure~\ref{fig:afr_workflow} distinguishes automated candidate retrieval from human review and the forwarding of an investigative lead.

\subsection{Gallery Enrollment and Probe Representation}
\label{subsec:gallery_probe}

A one-to-many (1:N) search compares an investigative probe with a collection of enrolled reference images, or \emph{gallery}. Depending on the system and jurisdiction, a gallery may contain booking photographs, corrections images, driver's-license or state-identification photographs, and other authorized government records. Michigan State Police (MSP), for example, describes its Statewide Network of Agency Photos (SNAP) gallery as containing images associated with arrestees, the Michigan Department of Corrections, and the Michigan Department of State, together with identifying information \cite{MSP_SNAP_FAQ}. The population represented in a gallery consequently depends on the sources from which its images were obtained. Commercial platforms can instead search large collections of web-sourced photographs. Clearview AI, for example, describes its platform as using a gallery containing tens of billions of publicly accessible facial images, a vendor-reported image count that is not a count of distinct persons \cite{clearview_overview_2026}. Whether a search uses an agency gallery or a commercial collection, the rules governing candidate review and transmission remain a separate operational question.

A gallery may also contain multiple photographs of the same person, making it necessary to distinguish enrolled images from distinct identities. Let the gallery contain $M$ images,
\[
\mathcal{I}_{G}=\{I_1,I_2,\ldots,I_M\}.
\]
A face recognition model $f_{\theta}(\cdot)$ processes each image to produce a $d$-dimensional numerical representation, sometimes called an embedding or template,
\[
\mathbf{t}_i=f_{\theta}(I_i), \qquad \mathbf{t}_i\in\mathbb{R}^{d}.
\]
The gallery templates are stored for subsequent comparison with an investigative probe; this formulation does not presume a particular model architecture or scoring scale.

The probe $I_p$ may be extracted from surveillance video or other imagery acquired without regard to biometric-recognition requirements, unlike reference photographs obtained under comparatively controlled conditions. Its facial information may be limited by resolution, blur, compression, pose, illumination, or occlusion (for example, by hats or sunglasses), sometimes in combination. Assessing image quality before a search is performed or a lead is advanced has accordingly been proposed as an operational safeguard \cite{kingEABQuality2023}. The probe is processed by the same recognition model, or a compatible processing pathway, to obtain
\[
\mathbf{t}_p=f_{\theta}(I_p).
\]
This numerical representation does not, by itself, establish the identity of the individual depicted.

\begin{figure*}[t]
    \centering
    \includegraphics[width=\textwidth]{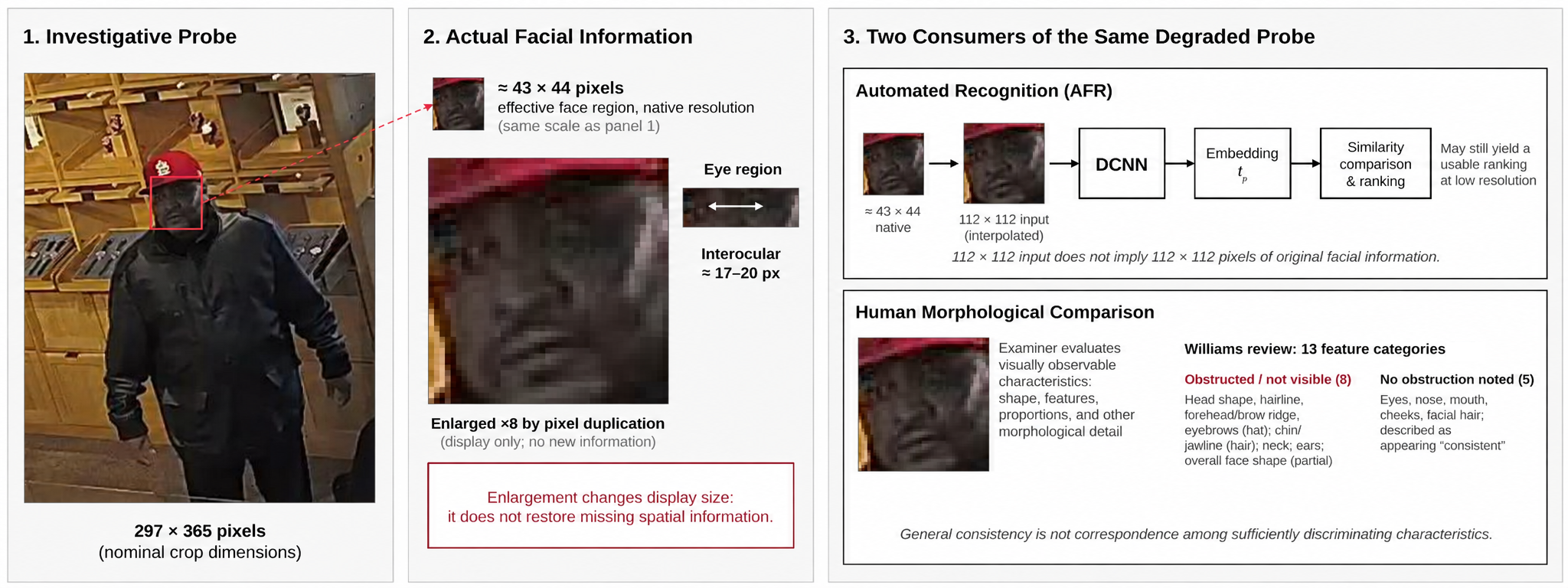}
    \caption{Williams investigative probe: nominal crop dimensions versus effective facial resolution ($\approx43\times44$ pixels; interocular distance $\approx17$--$20$ pixels), and the distinct information available to automated recognition and human morphological review. Enlargement does not restore missing spatial detail. Surveillance imagery and examiner findings are discussed in \cite{kingWilliamsExpert2023}.}
    \label{fig:probe_resolution}
\end{figure*}

The Robert Williams investigation illustrates the distinction between the nominal dimensions of an image and the facial information it contains. Although the cropped surveillance image submitted for searching measured approximately $297\times365$ pixels, its effective face region was estimated at approximately $43\times44$ pixels, with an interocular distance of about 17--20 pixels \cite{kingWilliamsExpert2023}. Figure~\ref{fig:probe_resolution} shows why enlarging the displayed image does not recover missing spatial detail and why automated recognition and human morphological comparison present different questions when the same degraded probe is used.

\subsection{One-to-Many Search and Candidate Generation}
\label{subsec:one_to_many}

The recognition system compares the probe template $\mathbf{t}_p$ with the enrolled templates $\mathbf{t}_i$. Let $S(\cdot,\cdot)$ denote the similarity function, with comparison scores
\[
s_i=S(\mathbf{t}_p,\mathbf{t}_i), \qquad i=1,\ldots,M.
\]
For a scoring convention in which larger values indicate greater similarity, let $\pi$ be a permutation of $\{1,\ldots,M\}$ such that $s_{\pi(1)}\geq\cdots\geq s_{\pi(M)}$. Without an additional score threshold, a search returning at most $K$ images produces the ranked list
\begin{equation}
\mathcal{C}_K(I_p)=\big[(I_{\pi(j)},s_{\pi(j)})\big]_{j=1}^{\min(K,M)}.
\label{eq:topk}
\end{equation}
This is an image-level ranking. If $y_i$ is the identity associated with $I_i$, the number of distinct identities is $N=|\{y_i\}_{i=1}^{M}|\leq M$. Some systems may return multiple photographs of the same person, whereas others consolidate enrollments into identity-level candidates. For example, $s(u)=\max_{i:y_i=u}s_i$ would assign identity $u$ its highest image score before ranking distinct identities, but this is only one possible aggregation rule. Enrollment updates, deduplication, list-length settings, and minimum similarity thresholds can alter the output, including the possibility of returning fewer than $K$ candidates or no candidates. A raw similarity score or rank is not itself a probability that the candidate is the person depicted in the probe, and when the true identity is absent from the gallery, every returned candidate is a non-mate \cite{nasem_frt_2024}. Score scales and transformations differ among systems, and a percentage reported in an investigative record should not be interpreted as a calibrated probability of identity without the underlying technical definition. In the Johnston case, public reporting describes an underlying 94\% score and a police-report description of 97\%, illustrating how inconsistent percentages can give a candidate unwarranted apparent credibility when their underlying meaning is not explained \cite{spiewak2026johnston}.

\begin{figure}[t]
\centering
\includegraphics[width=\columnwidth]{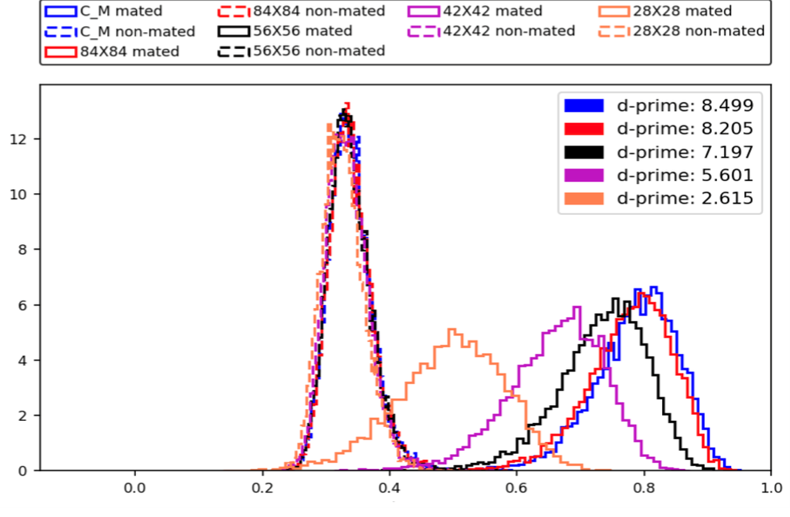}
\caption{Effect of reduced probe-face resolution on mated (solid) and non-mated (dashed) similarity-score distributions in a 1:N face identification experiment. In the illustrated group (C\_M), reducing facial resolution from 84$\times$84 to 28$\times$28
pixels shifts the mated scores downward while the non-mated scores remain comparatively stable, reducing $d'$, a measure of separation between the mated and non-mated score distributions. Reproduced from Pangelinan \emph{et al.}~\cite{pangelinan2024tts}; see that study for the experimental protocol and full analysis.}
\label{fig:quality_score_shift}
\end{figure}

The distinction between mated and non-mated comparisons helps explain how probe quality affects candidate ranking. Mated scores arise from comparisons of images of the same person, while non-mated scores arise from comparisons of different people. As probe-face resolution decreases, mated scores can shift toward the non-mated distribution, reducing their separation and allowing an incorrect identity to outrank the true one \cite{pangelinan2024tts,Bhatta2024BlurResolution,Pangelinan2026LowQuality}. Figure~\ref{fig:quality_score_shift} reproduces a published experimental result for the Caucasian male (C\_M) group in which the mated distribution shifts toward lower scores as resolution declines, while the non-mated distribution remains comparatively stable. These controlled experiments should not be interpreted as measurements of the commercial recognition algorithms used in the Williams investigation; the complete experimental conditions and demographic-group results are reported by Pangelinan \emph{et al.}~\cite{pangelinan2024tts}.

In the Williams investigation, MSP searched the SNAP gallery using systems from Rank One Computing (ROC) and NEC Corporation, with each search configured to return up to 243 candidates \cite{CoulsonDeposition}. Williams's expired driver's-license photograph appeared at rank nine in the ROC results, while a more recent photograph of Williams enrolled in SNAP was not returned by either algorithm \cite{kingWilliamsExpert2023}. A separate FBI search using the same probe yielded no candidate list returned to MSP. The analyst testified that the interface returned either 50 candidates or zero and that she did not know the reason for the zero response \cite{kingWilliamsExpert2023,CoulsonDeposition}. Beyond the rankings themselves, the number of candidates supplied for human review matters: studies have associated longer candidate lists with increased reviewer workload and false alarms \cite{heyer2018}. The National Academies therefore recommends minimum similarity thresholds and allowing a search to return no candidate rather than requiring a fixed-length list in every instance \cite{nasem_frt_2024}.

\subsection{Human Review and Investigative Lead Generation}
\label{subsec:human_review}

What happens after candidate generation depends on the agency and the procedures followed in the particular investigation. A returned candidate may receive an initial visual screening, a structured morphological comparison by a trained examiner, additional supervisory review, or some combination of these steps; a detailed forensic comparison should not be presumed merely because a human was involved. In some investigations, there may be no documented formal facial examination before information from the search is transmitted to a detective. The automated system ranks candidates using numerical representations of facial information, whereas a human reviewer assesses characteristics observable in the images; the two assessments are not interchangeable. Research by Clothier \emph{et al.}~\cite{clothier2024} also raises concern that untrained reviewers may accept plausible non-mated candidates returned by more accurate recognition algorithms.

Human examination is therefore a critical safeguard, but not an infallible error filter. The National Academies explicitly recognizes that human facial comparisons can produce both false matches and false non-matches, and that each additional non-matching candidate presents another opportunity for false acceptance \cite{nasem_frt_2024}. In the experiment reported by Phillips \emph{et al.}, only seven of 57 trained forensic facial examiners correctly adjudicated all 20 challenging image pairs, although forensic examiners as a group outperformed nonspecialist controls \cite{nasem_frt_2024,phillips2018face}. These controlled findings do not establish an operational error rate for investigative AFR searches, but they demonstrate that formal expertise cannot guarantee a correct judgment. An informal visual assessment by a detective or other person should not be equated with a structured forensic examination, particularly when the record does not articulate discriminating similarities, relevant differences, or the limitations of the source images.

The Williams case provides a documented example of a more structured review. An MSP forensic analyst selected Williams's expired driver's-license photograph from the ROC candidate list and conducted a morphological comparison using supplemental documentation addressing 13 facial-feature categories. In a review of the investigative lead documentation, overall head shape, hairline, forehead/brow ridge, and eyebrows were described as obstructed by the suspect's hat; the chin/jawline was obscured by hair; the neck was not visible; the ears were not fully visible; and overall face shape was partly obstructed. The eyes, nose, mouth, cheeks, and facial hair were the five categories without an obstruction notation, with observable variations described as appearing consistent between the images \cite{kingWilliamsExpert2023}.

The analysis concluded that the probe's limited quality and visibility did not provide a basis for finding uniquely identifying facial characteristics shared with Williams's driver's-license photograph \cite{kingWilliamsExpert2023}. The distinction is between general morphological consistency and correspondence among sufficiently discriminating characteristics, given the facial information actually available \cite{KlareJain2010,Merino2025PeepersPixels}. A trained examiner's judgment remains constrained by the available imagery; it does not convert a low-quality probe into a positive identification or establish that the candidate committed the crime.

The MSP analyst's assessment was reviewed by a supervisor and forwarded as an investigative lead, with documentation expressly warning that further investigation was necessary to develop probable cause for arrest \cite{kingWilliamsExpert2023,CoulsonDeposition,mspWilliamsLead2019}. More generally, whether human review is cursory or detailed, \emph{agreement with an AFR-generated candidate remains a visual assessment dependent on the original probe rather than an independent connection between the candidate and the criminal event}. The lead should therefore be treated as a hypothesis for investigators to test, not as a determination of identity or probable cause. However, an instruction to conduct further investigation leaves an essential question unanswered: what additional evidence meaningfully connects the AFR-derived suspect to the alleged offense?

The distinction between an algorithmically returned \emph{candidate list} and a reviewed \emph{investigative lead} is important when considering whether several people may be advanced. The Major Cities Chiefs Association (MCCA) recommends examining remaining candidates and treating the outcome of multiple sufficiently plausible leads for one probe as ``no potential lead''; its guidance does not limit the number of algorithmic candidates available for review \cite{mcca_frt_2021}. By contrast, the National Academies recommends using minimum similarity thresholds that may yield no candidate or several qualifying candidates, without establishing a universal rule for the number ultimately forwarded \cite{nasem_frt_2024}. The September 2026 draft from the Facial Identification Scientific Working Group (FISWG) leaves operational details to agency procedures~\cite{fiswg_investigative_leads_2026}. None of these authorities establishes that every agency follows a common one-lead rule.

\section{AFR and Probable Cause}
\label{sec:afr_probable_cause}

Once an AFR-generated investigative lead reaches a detective, the relevant question is no longer which gallery image received a high similarity score, but what evidence supports identifying the person as a suspect in the crime. We use \emph{suspect provenance} to describe how AFR and subsequent human decisions brought an individual into an investigation. This section considers the evidentiary consequences of that process and proposes a safeguard for investigations in which an AFR search first nominated the suspect, rather than identifications made independently of AFR. The distinct Vernau case shows why correctly identifying a person in the wrong evidence source also requires further investigation of the underlying criminal event.

\subsection{Probable Cause as the Legal Baseline}
\label{subsec:pc_baseline}

Probable cause is a fact-sensitive legal standard, not a numerical matching threshold. The Supreme Court assesses the facts and reasonably trustworthy information available to officers under the totality of the circumstances, requiring a basis particularized to the person arrested \cite{brinegar1949,beck1964,gates1983,pringle2003}. The National Academies recommends a multi-factor basis when AFR contributes to an arrest or investigation and disclosure of its role in probable cause and detention \cite{nasem_frt_2024}. These recommendations do not specify that additional factors must be evidentially independent of the facial-similarity hypothesis. The framework proposed here addresses this gap by recommending corroboration whose probative value does not depend on that hypothesis before an AFR-originated suspect is arrested.

\subsection{Traditional Eyewitness Identification and Probable Cause}
\label{subsec:traditional_eyewitness}

Existing law may treat a credible eyewitness identification as sufficient for probable cause, while exculpatory information and reasons to question the witness remain relevant \cite{wilson_russo_2000}. Eyewitness research identifies sources of error and supports safeguards, including double-blind administration, suitable fillers, appropriate instructions, and contemporaneous confidence statements \cite{wells1984,lindsay_wells1985,wells2020}. AFR changes the preceding selection step: even a properly administered lineup may include a particular suspect because that person was first nominated through a large-gallery face search. Thus, lineup integrity and suspect provenance are distinct questions.

\subsection{AFR Changes the Identification Pathway}
\label{subsec:afr_changes_pathway}

As discussed in Section~\ref{sec:probe_to_lead}, a larger gallery creates more opportunities to retrieve an innocent look-alike, a concern for operational searches spanning millions of images and commercial collections reported to contain tens of billions \cite{gao_frt_2023,argueta2026,clearview_overview_2026}.
Argueta \emph{et al.} investigated a further consequence of that selection process: whether the innocent candidate retrieved through a 1:N search becomes more likely to be selected by a witness in a subsequent photo lineup \cite{argueta2026}.

\begin{figure}[t]
    \centering
    \includegraphics[width=0.85\columnwidth]{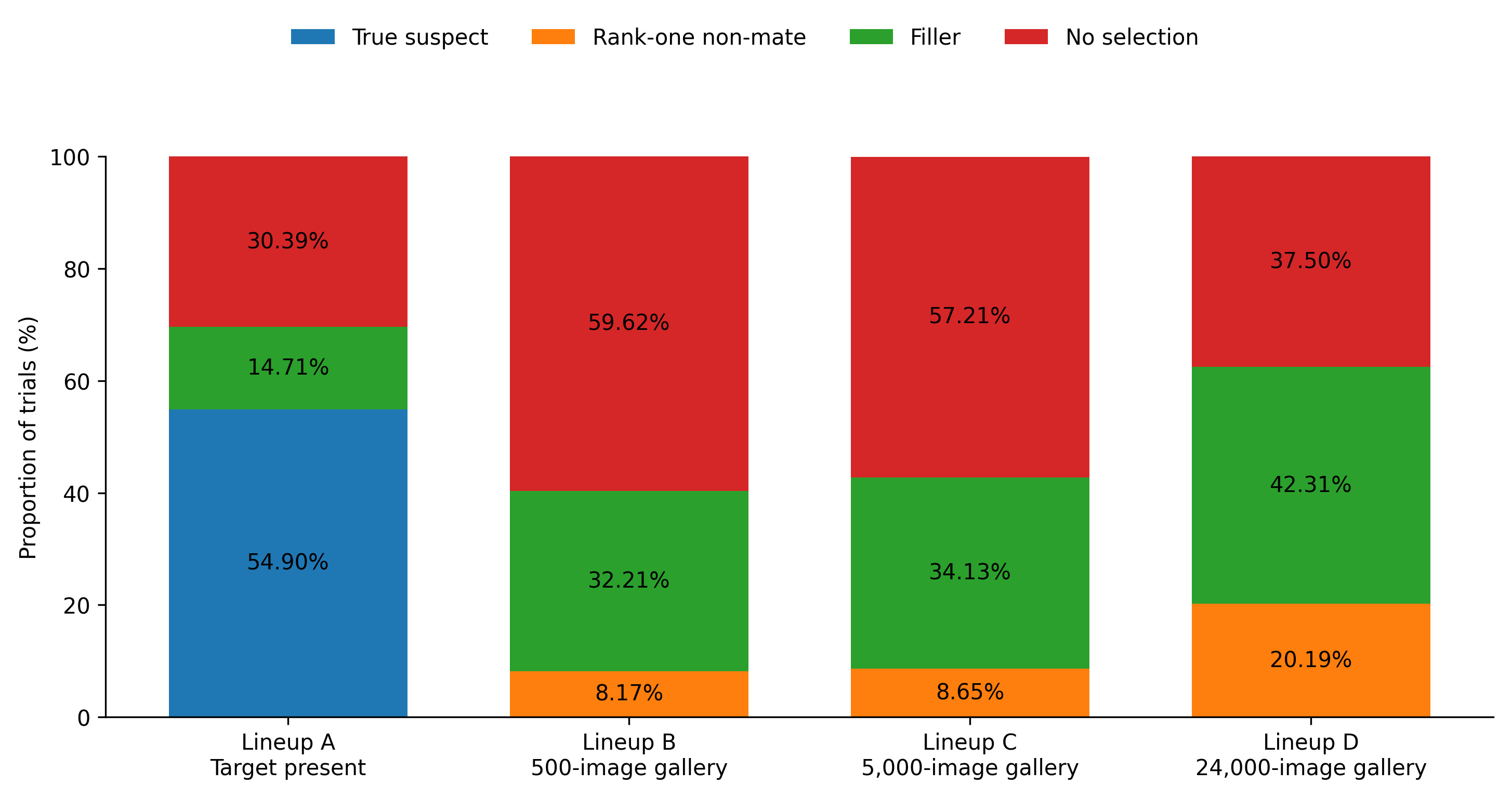}
  \caption{Selection breakdown by lineup condition, adapted from Fig.~5 of Argueta \emph{et al.} \cite{argueta2026}. Lineup A is target-present. Lineups B, C, and D replace the true suspect with the rank-one non-mate returned from galleries of 500, 5,000, and 24,000 images, respectively.}
    \label{fig:argueta_selection}
\end{figure}

The experiments placed innocent rank-one non-mated candidates drawn from galleries of 500, 5,000, and 24,000 images into photo lineups. Witnesses selected the innocent AFR-derived candidate in 8.17\%, 8.65\%, and 20.19\% of the respective conditions; the study also reported greater confidence in erroneous selections as gallery size increased \cite{argueta2026}. Figure~\ref{fig:argueta_selection} presents the reported selection breakdown. These are outcomes under the study's conditions rather than measured error rates for operational police lineups.

These results show that the automated selection of a suspect can shape a later identification even when the lineup is conducted as a distinct procedure. An eyewitness's memory may have originated independently of AFR and may contain genuinely probative information, but the AFR search can still determine which person is presented for recognition. Safeguards governing the administration of a lineup do not, by themselves, address how that individual came to be included.

\subsection{Limits of Human Confirmation}
\label{subsec:human_confirmation}

A photo lineup is not the only means by which an AFR-derived lead can acquire additional apparent evidentiary weight. Detectives may compare the returned candidate with surveillance imagery or ask a parole officer, probation officer, acquaintance, or family member to assess the candidate. What matters is the basis for the subsequent judgment, not simply that another person participated. For example, a parole officer familiar with Candidate X might reliably recognize that individual in a reference photograph without being able to determine whether Candidate X is the person depicted in a degraded crime-scene image. Similarly, a detective's visual agreement with an AFR result remains grounded in the same probe, although the detective has made an additional human judgment.

The qualifications of the person making a visual comparison are also relevant. Familiarity with Candidate X does not confer the training required for systematic morphological comparison of facial characteristics, which FISWG distinguishes from less formal assessment and comparison roles \cite{fiswg_methodology_2026}. Even trained examiners are limited by the facial information actually observable in the images; their expertise does not necessarily permit a positive identification from a degraded probe. \emph{Neither familiarity with the candidate nor professional expertise, by itself, establishes evidentiary independence from the AFR-generated hypothesis.}

Research on human--machine judgments supports this concern. Howard, Rabbitt, and Sirotin found that prior identity decisions influenced subsequent judgments of facial similarity, whether participants believed the decisions came from a human or computer \cite{howard2020}. In a different biometric modality, Dror \emph{et al.} found that an AFIS candidate's position influenced fingerprint-examiner decisions \cite{dror2012}. Two more recent studies bear directly on how people interpret automated recognition outputs. In simulated facial-recognition searches, Stewart and Kukucka found that purported confidence and biographical information influenced similarity judgments and candidate selections \cite{stewart_kukucka2025}. Using outputs of a high-performing AFR system in 1:1 face comparisons, Mueller \emph{et al.} found that scores and binary decisions affected response bias and confidence, particularly for difficult pairs \cite{mueller2026}. These controlled and modality-specific findings demonstrate the potential for contextual influences on human judgments, but none establishes an operational error rate for criminal 1:N investigations.

The Nijeer Parks investigation presents a distinct evidentiary circumstance because Officer Andrew Lyszyk had personally responded to the original incident before Parks was identified as an AFR candidate. After investigators obtained that lead, Lyszyk was shown a single photograph of Parks and indicated that Parks resembled the individual he encountered, according to court filings citing his deposition \cite{aclu_parks_amicus_2024}. His original firsthand observation was independent of AFR, but his subsequent assessment occurred after exposure to the candidate. Evaluating its contribution therefore requires attention to the original opportunity to observe the perpetrator, elapsed time, and manner of presenting Parks's photograph, rather than assuming that a witness with firsthand knowledge supplies wholly independent corroboration.

Steven Talley's wrongful identification, sometimes incorrectly characterized in published accounts as involving automated face recognition \cite{wesson2020talley}, illustrates a related concern arising from human visual identification and forensic facial comparison rather than an algorithmically generated candidate \cite{talley2017}. Following Denver bank robberies, anonymous tipsters identified Talley from surveillance images, and his estranged ex-wife and roommate also identified him after viewing the imagery. Following dismissal of initial charges, the FBI's Forensic Audio, Video, and Image Analysis Unit reported correspondence between Talley's known photographs and images from one robbery, including several facial characteristics, and concluded that the questioned individual appeared to be Talley. Subsequent employment records established an alibi for one robbery, another FBI comparison excluded him from that imagery, and a later height analysis found a substantial discrepancy in the remaining footage \cite{talley2017}.

The evidentiary issue is therefore not the number of people who agree, but whether their observations supply genuinely distinct information connecting the suspect to the event. As the proposed framework later expresses it, \emph{multiplicity is not independence}.

\subsection{Suspect Provenance in Judicial Decisions}
\label{subsec:disappearing_afr}

Judicial decisions involving AFR in criminal investigations reveal different treatments of the relationship between suspect provenance and subsequent identifications. The issue is whether evaluating a later identification procedure also adequately considers how the individual first became the suspect whose photograph was presented.
A candidate generated by AFR may be included in a photo lineup, selected by a witness, and then described in an arrest narrative chiefly through that selection, leaving the role of AFR in constructing the suspect hypothesis difficult to assess.

In \emph{People v. Shah}, facial recognition supplied the defendant's identity before police obtained his DMV photograph for a photo lineup from which the complainant selected him \cite{people_shah_2025}. When the defense sought discovery concerning the recognition process, the court described AFR as an investigatory tool and regarded possible false positives as immaterial in light of the subsequent complainant identification. In our view, treating possible AFR false positives as immaterial overlooks the search's role in determining whose photograph was presented in the lineup. A subsequent eyewitness identification may have evidentiary value, but it does not, by itself, resolve the reliability of the suspect-selection process.

A similar distinction appears in \emph{People v. Moore}, where facial recognition contributed to suspect identification before a witness selected Moore from a photo lineup \cite{people_moore_2022}. The court stated that the witness's selection had ``absolutely nothing to do'' with the methodology used to obtain Moore's photograph. The record also involved cellphone-related evidence, however, illustrating why visual identification and nonvisual evidence should be examined for their respective evidentiary bases rather than treated as interchangeable corroboration \cite{people_moore_2022}.

In \emph{People v. Torres}, the court denied Wade suppression (exclusion of an identification obtained through an unduly suggestive procedure) concerning double-blind photo lineups following an AFR lead, but granted Dunaway suppression (exclusion of evidence obtained through an arrest made without probable cause) because the People did not establish that the arresting officer had acted on communicated probable-cause information \cite{people_torres_2026}.
The court did not rely on the AFR result to establish probable cause and left open whether the origin of an AFR-derived suspect might affect reliability in a better-developed record. The decision distinguishes the administration of a photo lineup from the provenance and communication of information used to justify an arrest.

In \emph{State v. Miles}, an informant and social-media material initially identified the suspect before investigators conducted a facial-recognition search, so the case does not involve AFR originating the suspect hypothesis. Nevertheless, the New Jersey Supreme Court held that disclosure of the technology and its use could bear on challenges to later identifications, the investigation, and potential third-party guilt \cite{state_miles_2026}.

The litigation arising from Porcha Woodruff's arrest raised the issue of dependence more directly. An AFR search returned 73 possible matches before police advanced Woodruff as an investigative lead, after which the victim selected her from a photo lineup containing a different photograph of Woodruff \cite{woodruff_6thcir_2026}. Although the exact AFR-returned image was not reused, the search determined whose identity would be tested through the lineup. The district court granted summary judgment to Detective LaShauntia Oliver on the arguments Woodruff advanced; the Sixth Circuit affirmed on December 1, 2026, holding that the evidence available to the detective supported probable cause under existing law \cite{woodruff_2025,woodruff_6thcir_2026}. In addition to the eyewitness identification, the appellate court treated investigators' perception of resemblance between Woodruff and the surveillance footage as corroboration. That visual comparison remains within Path A under the evidentiary-independence framework proposed here. In its December 2024 amicus brief, the ACLU argued that the AFR-derived suspect nomination tainted the subsequent photographic lineup, rendering the eyewitness identification insufficient to establish probable cause \cite{aclu_woodruff_amicus_2024}. Neither the district court \cite{woodruff_2025} nor the Sixth Circuit \cite{woodruff_6thcir_2026} resolved the ACLU's AFR-dependence argument because Woodruff expressly disclaimed it, as the Sixth Circuit explained in footnote 1 of its opinion.

The outcome underscores the difference between the legal questions decided in that case and the operational safeguard proposed here. Taken together, these decisions reveal no consistent AFR-specific treatment of the relationship between subsequent visual identifications and the process that selected the suspect, and also underscore the need to distinguish among questions of discovery, eyewitness procedure, and probable cause.

\begin{figure*}[t]
  \centering
  \includegraphics[width=\linewidth]{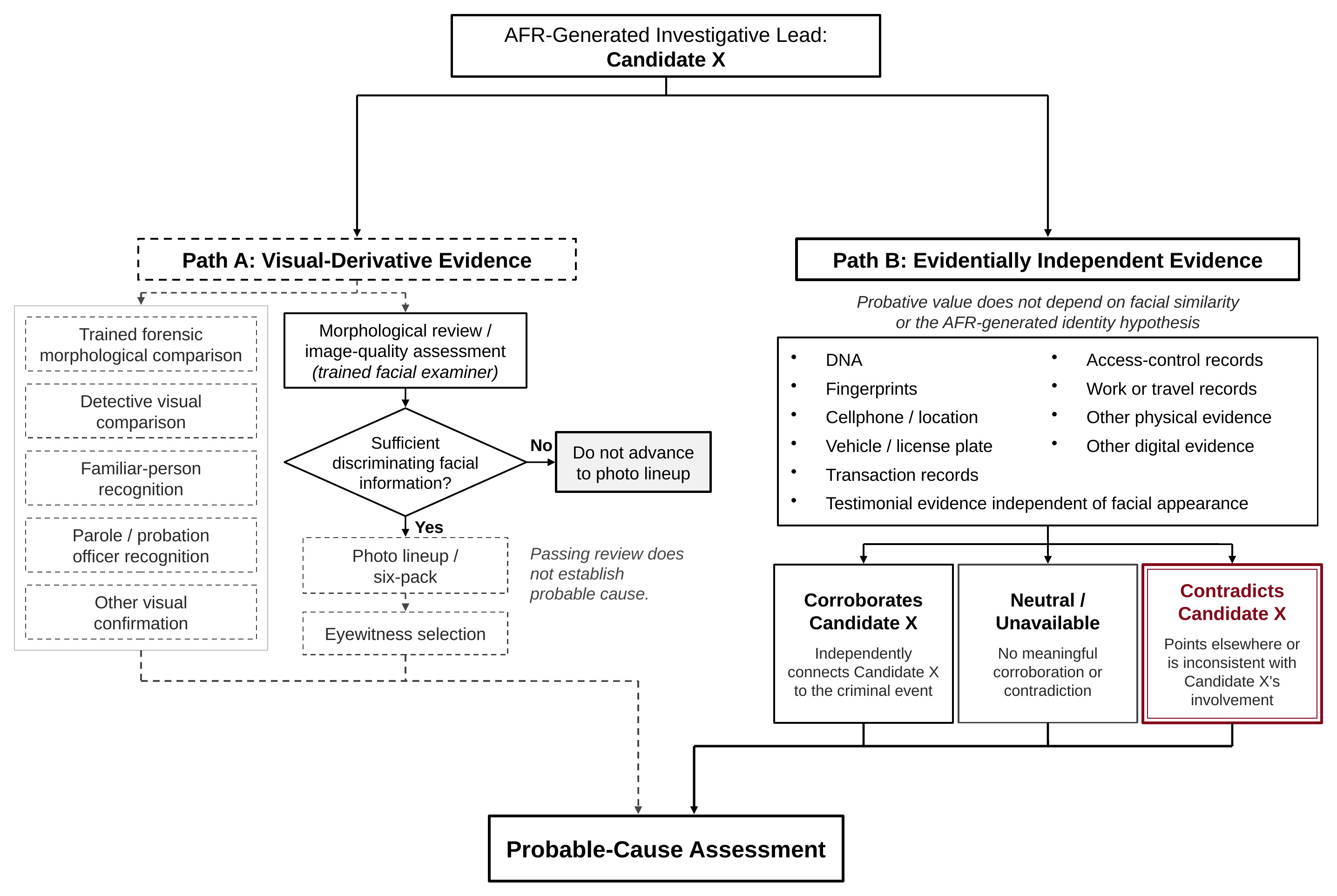}
  \caption{Investigative dependence and evidentiary independence following an AFR-generated investigative lead. Both pathways may be investigatively dependent on AFR because AFR may determine which person investigators examine next. Path B is evidentially independent when its probative value does not depend on the AFR-generated visual identity hypothesis and is sufficiently particularized to connect Candidate X to the criminal event. Under the proposed framework, Path A evidence may contribute to the totality of the circumstances but cannot substitute for Path B; if no Path B evidence exists, AFR plus subsequent visual confirmation is insufficient, standing alone, to establish probable cause.}
  \vspace{-1.0em}
  \label{fig:path_ab}
\end{figure*}

\subsection{Emerging Legislative and Policy Responses}
\label{subsec:policy_responses}

Maryland Criminal Procedure \S~2-502 bars treating an AFR result alone as probable cause or a positive identification and requires additional independently obtained evidence, while \S~2-503 separately requires verification by a trained individual \cite{maryland_2_502,maryland_2_503}. Indiana requires evidence beyond AFR before an AFR-derived suspect is placed in a lineup \cite{indiana_35_33_4_5_8}. These provisions operate at different stages of an investigation and should not be conflated with a uniform arrest-warrant standard.

Michigan State Police policy limits AFR output to an investigative lead, whereas Detroit policy requires a reliable independent basis before placing an AFR-derived suspect into a lineup \cite{msp_snap_policy,detroit_203_11}. Detroit policy and the Indiana statute thus address the same stage of the investigative process---placing an AFR-derived suspect in a photo lineup. The Detroit Williams settlement adds restrictions on warrant requests relying solely on an AFR lead and lineup identification \cite{williams_settlement_2024}.
These measures recognize the need for corroboration, although their legal status and precise evidentiary requirements differ.

\subsection{Existing Guidance and the Limits of Human Review}
\label{sec:guidance_limits}

Professional guidance likewise recognizes that candidate generation, trained human comparison, and evidence sufficient for an arrest are different matters. The Major Cities Chiefs Association cautions against treating an AFR lead as positive identification or relying strictly on a photo lineup to establish probable cause \cite{mcca_frt_2021}. FISWG's approved methodology addresses facial examination and reporting \cite{fiswg_methodology_2026}, while its guidance on generating and using investigative leads was released as a \emph{draft}, not an adopted standard \cite{fiswg_investigative_leads_2026}.

Although these authorities support careful review, documentation, and further investigation, they do not prescribe the Path A/Path B test advanced below. In particular, they do not establish a universally applicable requirement that corroboration supporting probable cause have probative force independent of the AFR-originated facial-similarity hypothesis.

\subsection{Investigative Dependence Vs. Evidentiary Independence}
\label{subsec:path_ab}

When AFR first nominates a person as a suspect, the evidence developed thereafter can be examined through two pathways, illustrated in Figure~\ref{fig:path_ab}. Path A concerns visual assessments of identity whose probative basis remains linked to the AFR-derived hypothesis. Path B concerns evidence that can connect the individual to the criminal event without relying for its probative force on that same facial-similarity hypothesis. The distinction also exposes a separate risk when AFR correctly identifies a person in an image but the image or account has been incorrectly attributed to the alleged offense.

\subsubsection{Path A: Visual-Derivative Evidence}

Path A includes examiner morphological comparison, detective visual comparison, photo lineup identification, and recognition by parole or probation officers, acquaintances, or family members. These assessments can provide information about visual consistency or a witness's recollection, but their existence alone does not supply an independently probative connection between the individual and the offense.

Where formal morphological comparison is performed, the examiner should document the characteristics actually available for comparison, the observed similarities and differences, and the limitations of the imagery rather than imply a positive identification unsupported by the probe. Under the proposed safeguard, meaningful review of the candidate should precede placement in an AFR-derived photo lineup, but such review and the later eyewitness selection both remain within Path A.

\subsubsection{Path B: Evidentially Independent Evidence}

Path B consists of evidence sufficiently particularized to connect an individual to a criminal event without relying for its probative force on facial resemblance. Depending on the offense and circumstances, this may include fingerprints, DNA, cellphone or other location records, vehicle or license-plate evidence, transactions, access-control data, employment or travel records, physical or digital traces, and testimony that supplies information other than facial identification. A distinctive tattoo, vehicle, or license plate visible in crime-scene imagery may also have separate evidentiary value when reliably associated with the individual and event. Neither a nonvisual form nor a loose geographic association is sufficient by itself; the evidence must be evaluated for specificity and reliability, consistent with the need for probable cause particularized to the individual \cite{pringle2003}.

Some evidence has both visual and nonvisual aspects, and its classification depends on the inference drawn. Recognizing a person's face falls within Path A, whereas contemporaneously recorded information placing the same person near the event may have a distinct basis under Path B. Resemblance between clothing in two photographs is a visual assessment, while recovery of a distinctive garment with reliable provenance may be independently probative. The same caution applies to tattoos or vehicles depicted in imagery: their usefulness depends on distinctiveness and how the observations are linked to the suspect, not merely on whether the information is something other than a face.

Crucially, \emph{evidentiary independence} does not require \emph{independent discovery}. An AFR lead may direct detectives to obtain Candidate X's cellphone records; if those records reliably place the candidate near the offense, their probative force can be independent of facial similarity even though AFR prompted their collection. Conversely, another person's visual comparison of Candidate X with the same probe remains within Path A. A witness who selects Candidate X from a photo lineup contributes a judgment informed by the witness's own memory, but the selection still does not count as Path B corroboration when AFR determined who was placed in the photo lineup. The distinction concerns the basis for the inference, not the order in which investigators obtained the information.

Evidence in Path B may support the suspect hypothesis, offer little information, or contradict it. Contradictory information must be considered rather than discounted because several visual assessments agree.

Several cases illustrate why independently probative evidence must be sought and tested for contradictions. The Dillon complaint alleges that license-plate-reader queries did not locate either of his vehicles in the relevant area and that this information was omitted from the warrant application \cite{dillon_complaint_2026}. Burgess later produced employment records placing him nearly 70 miles from the alleged offenses \cite{schecker2026burgess}, while Richardson's employment records placed him at work in North Carolina, nearly 400 miles from the Jacksonville transaction, despite two photo lineup selections \cite{brand2026richardson,gavino2026richardson}. In the Lorenzano-Nunez investigation, a search of an old MVD photograph produced 250 possible candidates before one was advanced; later DNA, fingerprint, and handwriting evidence excluded him, and reporting indicates that fingerprint comparisons had already pointed away from him before the arrest \cite{biscobing2026aboutface}. In the Nijeer Parks investigation, police collected fingerprints and items potentially containing the perpetrator's DNA but sought arrest warrants without waiting for forensic analysis results. Later reporting indicates that the physical evidence pointed toward another potential suspect, rather than Parks \cite{aclu_parks_amicus_2024,macmillan2025arrested}. The distinction is that potentially exculpatory fingerprint comparisons were reportedly available before Lorenzano-Nunez was arrested, whereas investigators sought warrants for Parks before the collected forensic evidence was tested.
\emph{Path B thus serves not only to corroborate but also to test and potentially falsify an AFR-generated suspicion.} Vernau provides a complementary example: AFR was reportedly correct about the person shown, but transaction records could have revealed that the footage depicted an unrelated legitimate banking activity \cite{macmillan2025arrested}. In Nick's Jacksonville case, the photographed individual was likewise not the person who sent the allegedly criminal messages. Nick recalled investigators attributing his identification to AFR, although the underlying search record has not been published. The account's registration and communication evidence, rather than facial identity alone, was needed to determine who had operated it \cite{payne2026nick}. Both cases demonstrate that independent evidence must connect a person to the alleged \emph{offense}, not merely confirm who appears in an image.

\subsubsection{Proposed Safeguard for AFR-Originated Suspects}
\label{subsec:proposed_rule}

Although traditional probable-cause doctrine can recognize sufficiently reliable eyewitness identifications under the totality of the circumstances \cite{wilson_russo_2000,gates1983}, we recommend that an arrest decision involving a suspect first nominated through AFR include sufficiently particularized Path B evidence. Its probative force should be independent of the facial-similarity hypothesis that initiated the investigation. This is an operational recommendation, not a claim that the Fourth Amendment already imposes a categorical nonvisual-corroboration requirement.

The scale of modern AFR searches and their influence on subsequent visual identifications call for close attention to how established probable-cause principles are applied to AFR-originated suspects.
In our view, evidence that merely repeats the AFR-originated facial-similarity hypothesis should not be treated as independent corroboration, regardless of the number of reviewers or identification procedures involved. One way to make the proposed safeguard operational is an \emph{AFR subtraction test}. Temporarily set aside the automated candidate result and the subsequent facial comparisons and photo-lineup selections involving the person nominated through that result. Then ask whether the remaining, sufficiently reliable and particularized evidence independently supports probable cause connecting that individual to the alleged offense. The purpose of this counterfactual inquiry is to expose dependence among evidentiary claims, not to suggest that all visual judgments are valueless or that current law mandates this procedure.

The proposal does not dismiss a qualified morphological assessment or a properly administered eyewitness identification, both of which may supply meaningful information. It instead distinguishes their visual basis from corroboration grounded in separate facts and expressly requires investigators to consider contradictory evidence. Nor must Path B evidence have been discovered without AFR; the technology may properly guide detectives toward records or physical evidence that independently supports or undermines the original hypothesis. The proposed safeguard is limited to AFR-originated suspect investigations, rather than identifications first made independently by witnesses.

\subsection{Disclosure and Review of the Arrest-Warrant Affidavit}
\label{sec:warrant_affidavit}

The arrest-warrant affidavit is where the investigative assertion that a particular individual is a suspect is presented for judicial evaluation. When AFR first supplied the suspect identity, the application should disclose the technology's role and the nature of subsequent corroboration, including whether the AFR search actually originated the suspect hypothesis. The National Academies similarly recommends timely disclosure to suspects, counsel, and judges of face recognition's role in ``lead identification, investigative detention, establishing probable cause, or arrest'' \cite[p.~124]{nasem_frt_2024}.

The cases illustrate how AFR provenance may be obscured in warrant narratives. In Randal Quran Reid's case, the affidavit reportedly attributed the identification to a ``credible source'' without disclosing AFR \cite{hill_mac_reid_2023}. The Beau Burgess affidavit similarly described identification through ``law enforcement resources,'' while an Orlando Police Department investigation later confirmed use of the FACES system after an official had denied it \cite{schecker2026burgess}. These cases show why acknowledging that a name emerged through investigative resources is not equivalent to disclosing how AFR contributed to the identification.

Disclosure alone is not enough if the AFR result is characterized misleadingly. In the Nijeer Parks case, the warrant described submission of the suspect image for facial recognition, a ``high profile comparison,'' and an investigator's subsequent visual conclusion after comparing a fraudulent-license image with Parks's driver's-license photograph \cite{aclu_parks_amicus_2024}. The underlying communication, however, identified Parks as a ``possible hit,'' and the request paperwork warned that the output was an investigative lead, not probable cause. Describing those steps without their limits risks implying greater evidentiary certainty than the process supports \cite{aclu_parks_amicus_2024}.

In the ongoing Dillon litigation, the complaint alleges that the warrant narrative described an AFR result as a ``93\% match on facial features'' and then characterized a lineup selection as identifying the same individual previously identified through facial recognition \cite{dillon_complaint_2026}. The complaint also alleges that the license-plate-reader results inconsistent with Dillon's involvement were omitted. These remain allegations, not adjudicated findings, but they illustrate the need to communicate both the limitations of an AFR result and material evidence that contradicts the suspect hypothesis.

The November 2026 opinion in \emph{Osorio v. Kilmer} presents a direct example of the importance of disclosing how a suspect was identified. Osorio was arrested in Florida on January 9, 2025, after a Kentucky detective allegedly relied on AFR and a purported visual comparison to associate him with a suspected check-fraud incident. The criminal complaint referred to ``investigative tools'' without identifying AFR, and the charges were later dismissed with prejudice after employment records placed Osorio in Nebraska at the time of the incident. In denying the detective's motion for judgment on the pleadings, the federal district court held that Osorio's allegations of misleading warrant representations and lack of independent corroboration were sufficient to permit his federal constitutional claims to proceed. The court was required to accept those allegations as true at this stage and did not make a final finding of exclusive AFR reliance \cite{osorio_kilmer_2026,scarcella2026osorio}.

The 2026 \emph{Torres} hearing presented a different limitation: although AFR use was known, the record lacked evidence about the software, gallery, candidate-list size, scores, criteria used to select the person whose photograph was forwarded, and probe quality. The court did not draw an adverse inference but recognized the relevance of this information when AFR determines who enters a photo lineup \cite{people_torres_2026}.

An affidavit requesting an arrest warrant should therefore identify how AFR first supplied the suspect identity and describe any relevant limitations;
distinguish later visual assessments from other corroboration; and disclose independently probative evidence, including material contradictions. These disclosures enable the judicial officer to evaluate whether apparent corroboration rests on different sources of information, without predetermining the probable-cause decision.

The reviewing judicial officer provides an important safeguard between an investigative hypothesis and the State's power to arrest. That safeguard requires more than a bare statement that AFR was used: the record should make clear \emph{whether AFR generated the suspect, what its output did and did not establish, and what evidence independently connects the individual to the alleged offense}. These are the questions the proposed framework is intended to bring into the probable-cause assessment.

\section{Demographic Considerations}
\label{sec:demographics}

Demographic differences in face-recognition error rates depend on the algorithm, evaluation dataset, image quality, operating point, and application. NIST has documented substantial variation across algorithms and testing conditions \cite{frvt3,nist_frte_1n_2026}. Results from one-to-one verification cannot automatically characterize one-to-many investigative identification, where gallery size and composition, candidate-list settings, and the probe affect the search outcome.

In a 1:N search, a probe is compared against an entire gallery, and candidate identities are ranked. The gallery's size and composition, whether the true identity is enrolled, and the quality of the probe all affect the interpretation of the returned list. Peer-reviewed investigations by Bhatta \emph{et al.} and Pangelinan \emph{et al.} analyze these operational factors, including blur, reduced facial resolution, and demographic differences, in the context of 1:N identification \cite{Bhatta2024BlurResolution,pangelinan2024tts}.

The demographics of publicly documented wrongful arrests should not, by themselves, be interpreted as demonstrating which mechanism caused a particular arrest. The National Academies noted the limitations of available case data for determining the contribution of demographic performance differences \cite{nasem_frt_2024}. The evidentiary-independence problem examined in this paper is independent of demographic performance differentials. Even when a matcher performs comparably across groups, an erroneous candidate may be reinforced through subsequent, dependent visual identifications.

\section{Societal Impact}
\label{sec:societal_impact}

The societal value of AFR derives in part from its ability to search repositories containing millions of images, a task that would be effectively intractable by manual examination. This capability can produce investigative leads that would otherwise be difficult to obtain. In Florida, AFR helped identify a fugitive using a driver's-license image associated with a different identity and, in a separate investigation, contributed to locating a missing child believed to have been trafficked \cite{fiswg_success_stories_2020}. Federal agencies have reported applications in child-sexual-exploitation investigations in which facial-recognition leads were followed by additional investigative work \cite{gao_frt_2023,dhs_fr_select_use_cases_2024}. These examples illustrate potential benefits of responsible investigative AFR use.

The consequences of error, however, differ substantially across applications. Whereas a failed authentication may be resolved by presenting another credential, an erroneous investigative lead may contribute to an arrest and the deprivation of an innocent person's liberty. Even when charges are dismissed, a wrongful arrest can result in lost employment, financial hardship, damaged reputations, and lasting consequences for individuals and their families. This difference makes the adequacy of the investigative process, rather than recognition accuracy alone, a matter of societal concern. The magnitude of that concern cannot be inferred from the number of publicly documented cases: the National Academies identified six known AFR-associated wrongful arrests in its 2024 report but acknowledged that incomplete information prevented determining whether those cases represented the full extent of the problem or merely the ``tip of the iceberg'' \cite{nasem_frt_2024}. The present case corpus likewise does not provide a basis for estimating prevalence.

Responsible deployment requires institutional safeguards extending beyond the person operating the face-recognition system. Developers and researchers can characterize technical performance under realistic probe-quality and gallery conditions, while agencies are responsible for translating that information into training, search procedures, documentation, and oversight \cite{nasem_frt_2024}. Human reviewers must communicate the scope and limitations of their assessments, and investigators must evaluate information that supports or contradicts an AFR-generated suspect hypothesis. Supervisors and prosecutors should ensure that the origin of the suspect and the basis for subsequent identifications are documented before an arrest-warrant application is submitted. Defense counsel and judicial officers, in turn, need access to sufficient information to assess the significance of the lead and the evidence offered in support of probable cause.

Implementation must also account for differences in agency resources. Larger departments may maintain specialized forensic units and independent review procedures that smaller agencies cannot readily duplicate. A workable safeguard should therefore specify the evidentiary and documentation functions to be performed without assuming identical staffing or technical infrastructure. Shared forensic services, standardized investigative-lead reports, and supervisory review offer possible approaches, although their effectiveness must be evaluated rather than presumed.

The purpose of these safeguards is not simply to improve investigative accuracy or efficiency, but to reduce the risk that a tentative lead acquires greater evidentiary weight than the information supporting it warrants. The Johnston prosecution shows that legal and reputational harms can also arise without custodial arrest \cite{spiewak2026johnston}. The proposed requirement for independently probative corroboration seeks to reduce that risk while preserving AFR's legitimate investigative value; whether it succeeds must be established through transparent implementation and empirical evaluation.

\section{Conclusions and Final Thoughts}
\label{sec:conclusion}

AFR is a valuable investigative capability, and NIST evaluations show that the best algorithms perform exceptionally well under favorable conditions~\cite{nist_frte_1n_2026}. Nevertheless, performance varies among algorithms, declines with probe quality~\cite{pangelinan2024tts,Bhatta2024BlurResolution,Pangelinan2026LowQuality}, and depends on system configuration and gallery composition. Even a highly accurate algorithm may nominate an innocent look-alike, particularly when the person sought is absent from the gallery~\cite{nasem_frt_2024}. Conversely, a correct facial identification may still associate an individual with imagery unrelated to the alleged offense. The risk of wrongful arrest therefore cannot be explained by algorithmic accuracy alone.

Human review, investigative-lead disclaimers~\cite{msp_snap_policy}, and established probable-cause procedures are intended to prevent erroneous leads from becoming arrests. Yet the criteria for advancing candidates are not consistently defined or empirically validated, and the cases examined here include leads advanced by trained morphological examiners and by investigators without documented training in morphological comparison. Although these cases do not establish the prevalence of wrongful arrests involving AFR, they demonstrate that existing safeguards have not consistently prevented erroneous leads from acquiring evidentiary significance.

AFR also extends the geographic reach of criminal investigations, potentially directing attention toward individuals far removed from the location of an offense~\cite{biscobing2026aboutface,ratanpal2026lipps,brand2026richardson,osorio_kilmer_2026}. Investigators must therefore establish probable cause with the understanding that an AFR-generated lead may be an innocent look-alike. A subsequent judgment that the candidate resembles the probe, whether by an examiner, detective, or witness, cannot establish identity or alone support probable cause. Further investigation should determine whether the person could have been present, whether an alibi places the person elsewhere, and whether physical or documentary evidence supports or contradicts the original hypothesis.

The proposed framework addresses this evidentiary question without attempting to redefine probable cause or prescribe a new constitutional standard. It distinguishes visual assessments that depend on the AFR-derived facial-similarity hypothesis from independently probative evidence connecting the suspect to the alleged offense, and provides an operational means of evaluating whether that hypothesis has been meaningfully tested. Effective implementation requires documentation of the search and subsequent human assessments, disclosure of suspect provenance and material contradictory evidence, and warrant applications that permit informed judicial review. These safeguards seek to preserve AFR's substantial investigative value while reducing the risk that an innocent person is arrested because an investigative lead was repeatedly confirmed through visual comparison rather than meaningfully tested through independent evidence.

\section*{Disclosure}
M.C.K. served as an expert witness for the plaintiff in \emph{Williams v. City of Detroit et al.}, filed an amicus curiae brief in \emph{State v. Miles}, and served as a member of the National Academies of Sciences, Engineering, and Medicine \emph{Committee on Facial Recognition: Current Capabilities, Future Prospects, and Governance}, which authored the 2024 consensus study report \emph{Facial Recognition Technology: Current Capabilities, Future Prospects, and Governance}. These matters and the National Academies report are discussed or cited in this article. These roles are disclosed to make M.C.K.'s prior involvement in the underlying records and source material transparent.
K.W.B. has been on the technical advisory board of FaceTec (facetec.com) and Asignio (asignio.com) and owns stock in those companies.
Results in this paper are unrelated to activities or products of either company.

\ifCLASSOPTIONcaptionsoff
  \newpage
\fi

\bibliographystyle{IEEEtran}
\bibliography{main}

\begin{IEEEbiography}[{\includegraphics[width=1in,height=1.25in,clip,keepaspectratio]{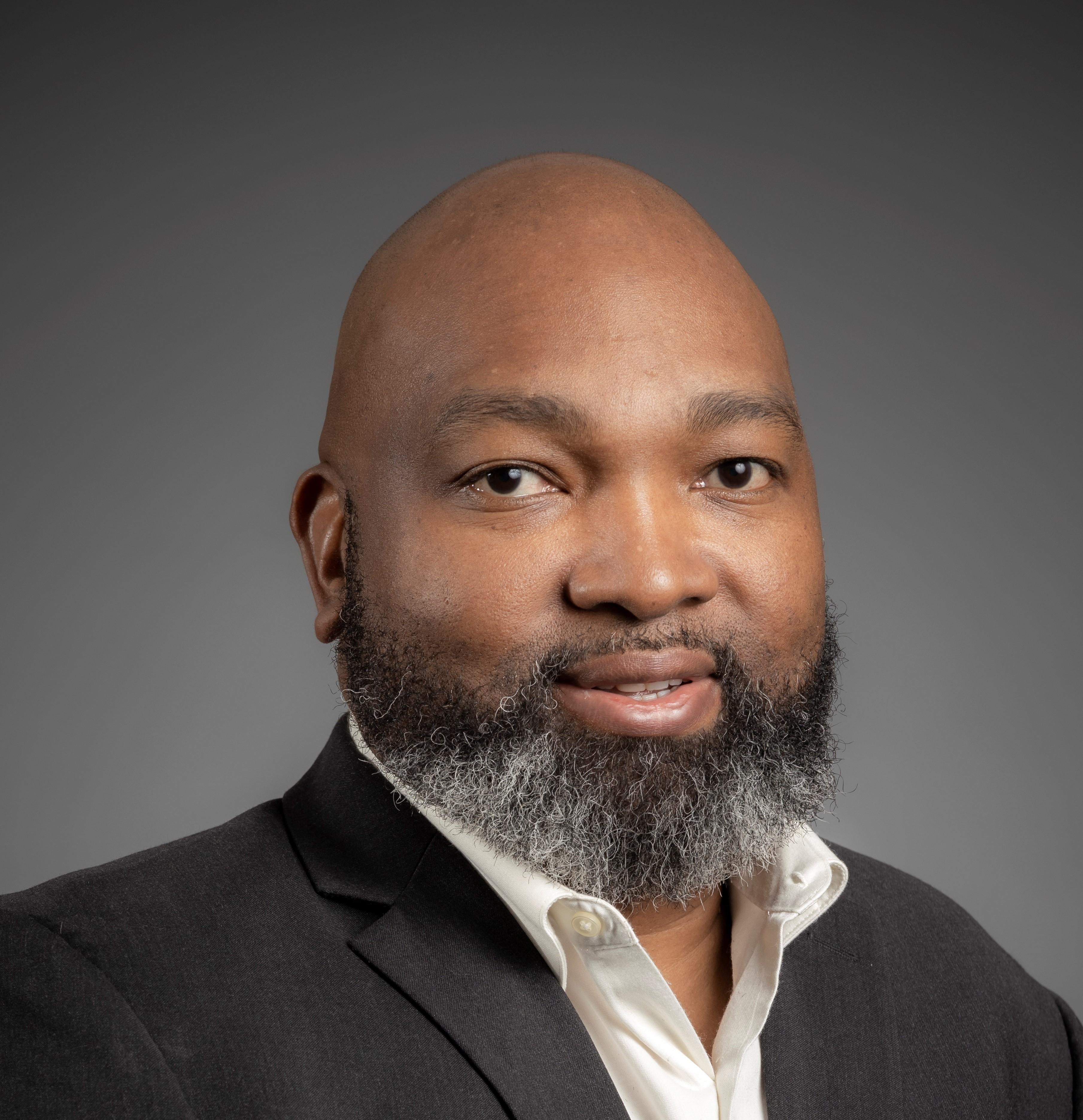}}]{Michael C. King (Senior Member, IEEE)}
is Executive Director of the Florida Tech Research Institute and Professor and L3Harris Endowed Chair for Assured Information in the Department of Electrical Engineering and Computer Science at Florida Institute of Technology. He previously served 14 years in the U.S. Intelligence Community in technical and program leadership roles at the CIA, NSA, and IARPA, where he created the Biometric Exploitation Science and Technology (BEST) Program. His research interests include biometrics, identity, low-quality image and video exploitation, advanced sensors, and computational imaging.
\end{IEEEbiography}

\begin{IEEEbiography}[{\includegraphics[width=1in,height=1.25in,clip,keepaspectratio]{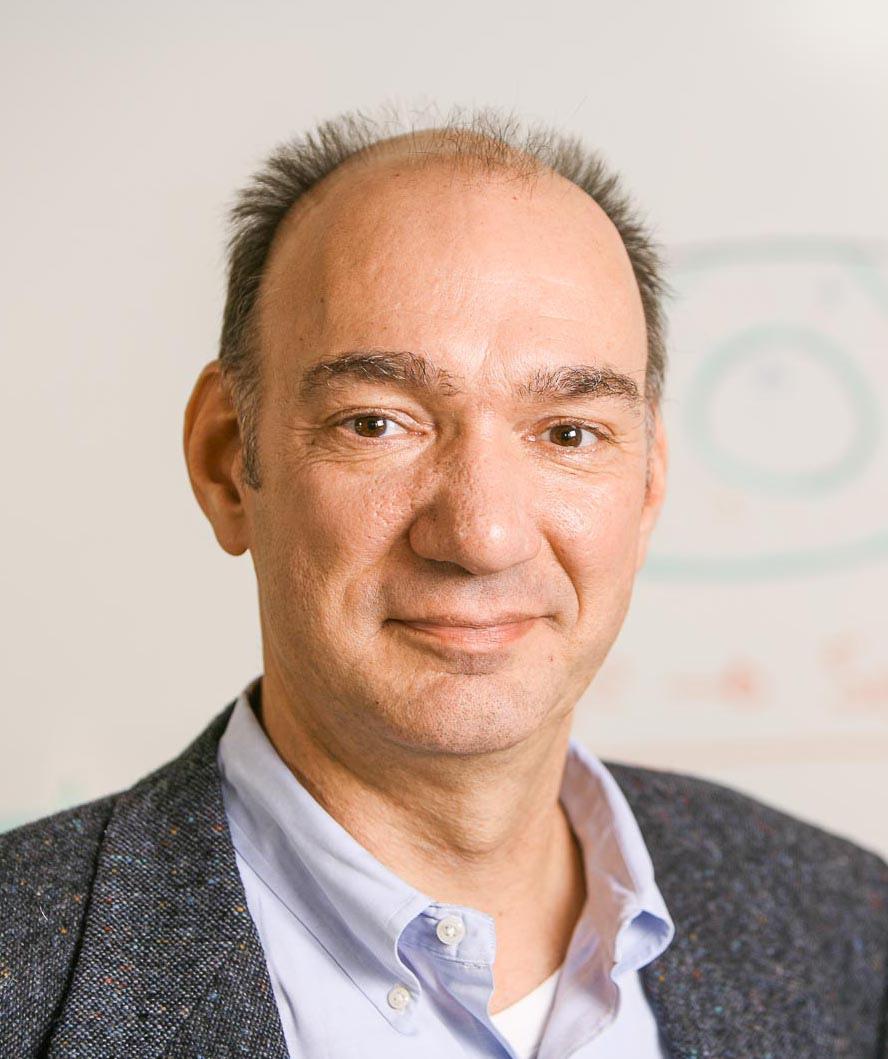}}]{Kevin W. Bowyer (Fellow, IEEE)}
is the Schubmehl-Prein Family Professor of Computer Science and Engineering at the University of Notre Dame. He is a Fellow of the IEEE, IAPR, and AAAS, and received the IEEE Computer Society Technical Achievement Award for pioneering contributions to biometrics. He has served as Editor-in-Chief of the IEEE Transactions on Biometrics, Behavior and Identity Science and the IEEE Transactions on Pattern Analysis and Machine Intelligence.
\end{IEEEbiography}

\end{document}